\documentclass[conference]{IEEEtran}
\IEEEoverridecommandlockouts
\usepackage{cite}
\usepackage{amsmath,amssymb,amsfonts}
\usepackage{textcomp}
\usepackage{xcolor}
\usepackage{booktabs}
\usepackage[hyphens]{url}

\begin{document}

\title{Per-Relation Reliability of LLM-Based Knowledge Graph Extraction: A Verification-First Study on Scientific Abstracts\thanks{Accepted at the 17th International Workshop on Advances in Networking and Computing (WANC), held with CANDAR 2026. \copyright~2026 IEEE. Personal use of this material is permitted. Permission from IEEE must be obtained for all other uses, in any current or future media, including reprinting/republishing this material for advertising or promotional purposes, creating new collective works, for resale or redistribution to servers or lists, or reuse of any copyrighted component of this work in other works.}}

\author{
\IEEEauthorblockN{Shandong He}
\IEEEauthorblockA{
\textit{Kyushu University}\\
Fukuoka, Japan\\
\texttt{he.shandong.746@s.kyushu-u.ac.jp}
}
\and
\IEEEauthorblockN{Kenji Ono\textsuperscript{*}}
\IEEEauthorblockA{
\textit{Kyushu University}\\
Fukuoka, Japan\\
\texttt{keno@cc.kyushu-u.ac.jp}\\
\textsuperscript{*}Corresponding author
}
}

\maketitle

\begin{abstract}
LLMs can extract triples for knowledge graphs, but some
relation types may be less reliable than others. We
extracted six relation types from 200 arXiv computer-science
abstracts. One annotator checked 360 triples from 155
abstracts against the source text. Precision ranged from
.45 to .75 across relations (cluster-adjusted $p=.012$).
\texttt{IMPROVES\_OVER} reached .75, while
\texttt{ADDRESSES\_TASK} reached only .45. In 60\% of
the errors, both entities appeared in the text, but the
relation between them was not supported. Two LLM judges
accepted 86--90\% of triples, compared with 65\% for
the human annotator. Using the same labeled sample, we
found that checking the three least reliable relation
types covered 62\% of errors while checking half the
triples. These results may help prioritize human review.
They are limited to one corpus and one annotator.
\end{abstract}


% =====================================================================
\section{Introduction}
Prompting a large language model to extract (head, relation, tail) triples from text has become the default approach for knowledge graph construction. Published pipelines range from iterative zero-shot prompting \cite{carta2023iterative} to ontology-driven generation with dedicated benchmarks \cite{mihindukulasooriya2023text2kgbench}. Once such a graph is used, the correctness of the extracted triples is typically assumed rather than measured. Where correctness is measured, the result is a single score for an entire graph \cite{chen2025effective}.

What these scores share is their unit: they characterize a whole corpus or a whole graph, while the extraction itself succeeds or fails one relation at a time. This paper reports reliability at that unit: verification-first, per-relation-type precision, with a human judging each extracted triple against its source abstract.

We extracted typed triples from 200 arXiv CS abstracts under a frozen six-relation schema, using two pinned GPT-4.1 tiers, and had a single annotator judge 360 stratified-sampled triples against their abstracts. Precision varies with the relation type ($\chi^2(5)=14.63$, $p=0.012$, corrected for clustering within source abstracts), spanning .45 to .75 once tiers are pooled, while no tier difference is detectable.
The ordering contradicts our design-time expectation: the most inferential relation, \texttt{IMPROVES\_OVER}, is among the most reliable, while the seemingly simple \texttt{ADDRESSES\_TASK} is the least. Errors are dominated by over-reading rather than fabrication, and a Gemini judge, checked blind against the human, accepts 90\% of triples where the human accepts 65\% ($\kappa=0.23$) --- the check stays with the human, and the question becomes where their effort should go.

This paper contributes:
\begin{itemize}
    \item a per-relation-type reliability profile of LLM KG
    extraction on CS abstracts, with the relation effect
    statistically tested and model tier included as a control;
    \item an account of \emph{why} relations differ --- three independently measured layers (error profile, typing shape, automatic verifiability) that do not reduce to one ordering;
    \item a verification-first protocol with a frozen rubric,
    released judgments, and an intra-annotator test--retest
    assessment;
    \item a replay of verification policies over the judged sample: the judge over-accepts where verification is most needed, while routing by relation type captures 62\% of the errors by checking half of the sampled triples.
\end{itemize}

% =====================================================================
\section{Related Work}
\label{sec:related}
Triple extraction predates LLMs: open information extraction systems have produced (head, relation, tail) triples from text long before language models did \cite{angeli-etal-2015-leveraging}. Its known problem is unconstrained output: the same entity surfaces in different written forms. OpenIE has no inventory of relation types; our schema fixes six, which is what makes a per-relation report possible in the first place.

Carta et al. \cite{carta2023iterative} construct a knowledge graph with iterative zero-shot prompting and have human assessors judge each extracted entity, type, and triple against the source text. This is the closest protocol to ours. But precision is reported by task category, so all relations appear as one aggregate column.

Chen et al. \cite{chen2025effective} score graphs with a GPT-4.1 judge and document that the judge over-estimates quality. Ghanem and Cruz evaluate construction with automatic graph-matching metrics \cite{ghanem2024finetuning}, later adding BERTScore similarity with hallucination and omission rates \cite{ghanem2025enhancing}. GraphJudger \cite{huang2024graphjudger} uses a fine-tuned LLM to filter triples from a closed-source generator --- a judge inside the pipeline, with no human verifier. All of these report automatic or aggregate scores.

Text2KGBench \cite{mihindukulasooriya2023text2kgbench}
benchmarks ontology-driven generation, scored per ontology and per template. SciERC \cite{luan-etal-2018-multi} annotates 500 AI abstracts for entities, relations, and coreference; SciER \cite{zhang-etal-2024-scier} extends this to full-text papers over a Dataset/Method/Task schema. Both evaluate against a full gold set with corpus-level F1.

Existing evaluations differ in the unit they report: corpus-level F1
\cite{luan-etal-2018-multi,zhang-etal-2024-scier}, per-template scores
\cite{mihindukulasooriya2023text2kgbench}, or human precision aggregated by task
category \cite{carta2023iterative}. We are not aware, however, of an evaluation that reports verification-first precision --- judged against the source text, with no gold set --- per individual relation type for end-to-end LLM triple extraction.

The claim bounds our survey rather than the world: we screened 69 papers across the Text2KG (2022--2025), ELMKE (2024--2025) and QKG (2026) workshop volumes, reading three candidates at full text, and found none reporting precision per individual relation type.\footnote{The volume list, the screening criterion, and the three full-text candidates with exclusion reasons are released with the code.}

Supervised relation extraction reports per-class F1 as a matter of course, so per-relation numbers are not themselves new. Two divergences keep the question open. The \emph{instrument} differs: gold-set F1 presupposes exhaustive annotation, and re-annotating 4{,}053 DocRED documents to recover overlooked triples raised reported F1 by roughly 13 points \cite{tan-etal-2022-revisiting} --- our verification-first protocol needs no recall annotation at all. The \emph{object} differs: LLM-era RE evaluation still classifies a given entity pair over a closed relation set, including on SciERC \cite{wan-etal-2023-gpt}, whereas we evaluate end-to-end extraction in which the model also chooses the entities.
% =====================================================================
\section{Study Design}
\label{sec:design}
\subsection{Corpus and Schema}
\label{subsec:corpus}
We queried the arXiv API for abstracts whose primary category is cs.AI, cs.CL, or cs.LG. The submission window was 2026-06-15 to 2026-06-21 (UTC). The primary category filter matched 1,208 papers, of which 200 were sampled with a fixed seed (42). Abstracts are dense in entities of interest (tasks, methods, datasets, metrics), are uniformly available, and keep the token cost low. The corpus is frozen and released with the
paper.\footnote{\url{https://github.com/lorendw7/not-all-relations-are-equally-reliable}} The abstracts were submitted after the extractor snapshot dates. This reduces the likelihood of exact overlap with the training data,
but we did not audit earlier versions or related text.

The schema comprises six relation types over five entity types (Paper, Method, Task, Dataset, Metric). Four are headed by the paper --- \texttt{PROPOSES} and \texttt{USES\_METHOD}  (Paper$\rightarrow$Method), \texttt{ADDRESSES\_TASK} (Paper$\rightarrow$Task), \texttt{REPORTS\_METRIC} (Paper$\rightarrow$Metric) --- and two link entities: \texttt{EVALUATED\_ON} (Method$\rightarrow$Dataset) and \texttt{IMPROVES\_OVER} (Method$\rightarrow$Method). We extract only named or specific entities. \texttt{IMPROVES\_OVER} requires an explicit claim of superiority; ``comparable'' does not count. The six relations were chosen deliberately to span a spectrum from surface-anchored claims (\texttt{PROPOSES}, \texttt{REPORTS\_METRIC}) to inferential ones (\texttt{IMPROVES\_OVER}, \texttt{ADDRESSES\_TASK}); this spread is itself part of the experimental design, since it is what lets a relation-level effect show at all.

\subsection{Extraction}
\label{subsec:extraction}
We called the OpenAI API with Structured Outputs: a strict JSON schema that forces the model to return a list of typed triples. Strict mode constrains the \emph{shape} of the output --- each triple carries a relation drawn from a six-name enum and head and tail types drawn from a five-type enum --- so malformed output is not a problem. Independent global enums cannot express which entity types are legal for \emph{each} relation, however, so whether \texttt{USES\_METHOD} in fact runs Paper $\rightarrow$ Method is checked afterwards (Sec.~\ref{subsec:typing}), not enforced at decoding time. We ran two tiers from the same family, pinned to the dated snapshots \texttt{gpt-4.1-2025-04-14} and \texttt{gpt-4.1-mini-2025-04-14}. The accuracy run used \texttt{temperature=0} over all 200 abstracts, the consistency sub-study \texttt{temperature=0.7} with \texttt{K=3} over the first 40 abstracts --- a convenience choice made to bound API cost; the sub-study accordingly supports only descriptive claims (Sec.~\ref{subsec:consistency}). Reasoning models such as GPT-5.x expose no \texttt{temperature} parameter and were excluded for that reason.  Extraction produced 978 triples with \texttt{gpt-4.1-2025-04-14} and 853 with \texttt{gpt-4.1-mini-2025-04-14}.

\subsection{Verification Protocol}
\label{subsec:verification}
We do not build a full gold set, which would require a human to recall every correct triple. Instead, for each extracted triple the annotator made a grounded binary judgment: does the abstract support it? A verdict of correct asserts factual support only; whether the triple's entity types are legal under the schema is measured separately, on the structural axis of Sec.~\ref{subsec:typing}, and never enters the verdict. All judgments were made by a single annotator, the first author, following a written rubric whose definitions and edge cases were frozen before labeling began; the rubric is released with the code.
Each model $\times$ relation cell contributed 30 triples drawn with a fixed sample seed (42) --- all 1,831 are too many for one annotator --- and every cell had at least 30 available, so no relation is under-sampled. The annotator saw only the abstract and the triple; the type-check result was withheld so that the factual and structural axes stay independent. We compute $\mathrm{precision} = \mathrm{correct} / \mathrm{extracted}$ for every cell. The 360 verdicts come from only 155 distinct abstracts, so they are not 360 independent draws: triples from one abstract share its phrasing and ambiguity. We measure that clustering rather than assume it away --- intraclass correlation 0.112 over 155 clusters, whose Kish size-weighted mean size is 3.24 (arithmetic mean 2.32), giving a design effect of 1.25, and an effective sample size of 288 --- and account for it in two places. Intervals are 95\% cluster-bootstrap intervals, resampling abstracts with replacement ($B=10{,}000$, seed 20260806) so that an abstract's triples stay together in every replicate, and constructed on the logit scale so that a bound cannot fall on 0 or 1. The omnibus tests carry a Rao--Scott first-order correction, $\chi^2_{\mathrm{adj}} = \chi^2/\mathrm{DEFF}$ at unchanged degrees of freedom.

\subsection{Annotation Reliability}
\label{subsec:reliability}
A single annotator judged all 360 triples, so there is no inter-annotator agreement. We used two other checks instead. Check one is an intra-annotator test--retest. The annotator blindly re-judged a frozen 40-triple subset about two weeks later. The two passes agree on 77.5\% of triples
(Cohen's $\kappa=0.48$), indicating imperfect repeatability
on this subset. This measures within-annotator agreement,
not annotation accuracy or an upper bound on agreement
achievable by another rater. Check two is an LLM judge. We used \texttt{gemini-2.5-flash} as a cross-family check,
at \texttt{temperature=0} with thinking disabled. It saw only
the abstract and the triple. We also used \texttt{claude-haiku-4-5} with the same rubric and inputs.
The two judges differ in provider, training, and model design,
so this comparison does not isolate the effect of model family.

% =====================================================================
\section{Results}

\subsection{Precision Varies With Relation Type}

Table~\ref{tab:precision} reports precision per relation type, by tier and pooled; across the twelve cells it ranges from .40 to .87, and pooling to $n=60$ per relation gives .45 to .75. Precision varies with the relation type ($\chi^2(5) = 14.63$, $p = 0.012$), while across model tiers no such difference is detectable --- .639 for \texttt{gpt-4.1} against .667 for the mini ($n=180$ each; $\chi^2(1) = 0.25$, $p = 0.62$). Both statistics carry a Rao--Scott first-order correction for clustering within abstracts (Sec.~\ref{subsec:verification}). The relation effect is concentrated rather than uniform: \texttt{ADDRESSES\_TASK} alone contributes 59\% of the statistic. Our design-time hypothesis did not survive: we expected surface relations such as \texttt{PROPOSES} to be reliable and inferential ones such as \texttt{IMPROVES\_OVER} to hallucinate; the table shows the opposite.

\begin{table}[t]
\caption{Precision per Relation Type, by Tier and Pooled ($n=30$ per cell,
$n=60$ pooled). Intervals are 95\% cluster-bootstrap intervals on the logit
scale, resampling abstracts ($B=10{,}000$, seed 20260806)}
\label{tab:precision}
\centering
\footnotesize
\begin{tabular}{lcccc}
\toprule
Relation & \texttt{gpt-4.1} & \texttt{mini} & Pooled & 95\% CI \\
\midrule
\texttt{IMPROVES\_OVER}  & .73 & .77 & .750 & [.610,\,.852] \\
\texttt{USES\_METHOD}    & .63 & .87 & .750 & [.640,\,.835] \\
\texttt{PROPOSES}        & .80 & .63 & .717 & [.584,\,.820] \\
\texttt{EVALUATED\_ON}   & .63 & .70 & .667 & [.523,\,.785] \\
\texttt{REPORTS\_METRIC} & .53 & .63 & .583 & [.441,\,.713] \\
\texttt{ADDRESSES\_TASK} & .50 & .40 & .450 & [.320,\,.587] \\
\bottomrule
\end{tabular}
\end{table}

\subsection{How Relations Fail}
\label{subsec:errors}
Classifying the 125 incorrect triples by error type sharpens
the picture. \texttt{spurious} accounts for 60\% (75/125):
both entities appear in the text, but the text does not
support the relation asserted between them.
\texttt{wrong\_relation} and \texttt{wrong\_span} account
for 18\% each (22/125 apiece) --- the entities are right but
linked by the wrong relation, or a head or tail span is
distorted or truncated enough to break the entity's identity.
Only 5\%
(6/125) are outright hallucinations, and \texttt{inverted}
never occurred. These models rarely fabricate; they routinely
over-claim --- rarest in \texttt{PROPOSES}, densest in the two
weakest relations, as the account predicts.
\texttt{wrong\_relation} errors concentrate
in \texttt{PROPOSES} and \texttt{USES\_METHOD} (14 of 22) ---
the pair that shares the same Paper$\rightarrow$Method typing
and sits closest semantically, precisely the boundary our
annotation rules had to legislate.

\subsection{Typing Shape and Structural Violations}
\label{subsec:typing}
Table~\ref{tab:typeviol} reports the structural axis: whether each triple's entity types are legal under the schema. The check is deterministic and covers all 1,831 extracted triples, so there is no sampling error. \texttt{IMPROVES\_OVER} is the only relation whose head and tail carry the same entity type, and the only one with no violations at all, in either tier. Every Paper-headed relation degrades, with \texttt{USES\_METHOD} worst at 64\% and 61\%. Most violations put a Method entity in the head position that the schema reserves for the paper: the models prefer to draw edges between entities. This points to the schema's typing design rather than to model capability; testing that would require re-typing and re-running, which we leave to future work.

\begin{table}[t]
\caption{Type-Violation Rate (All Extracted Triples, $T=0$)}
\label{tab:typeviol}
\centering
\footnotesize
\begin{tabular}{llcc}
\toprule
Relation & Typing & \texttt{gpt-4.1} & \texttt{gpt-4.1-mini} \\
\midrule
\texttt{IMPROVES\_OVER}  & M$\rightarrow$M & 0\% (0/96)    & 0\% (0/61) \\
\texttt{PROPOSES}        & P$\rightarrow$M & 3.9\% (8/206) & 39\% (81/208) \\
\texttt{ADDRESSES\_TASK} & P$\rightarrow$T & 10\% (16/157) & 39\% (73/187) \\
\texttt{REPORTS\_METRIC} & P$\rightarrow$Me& 16\% (19/121) & 26\% (27/103) \\
\texttt{EVALUATED\_ON}   & M$\rightarrow$D & 23\% (44/190) & 20\% (43/211) \\
\texttt{USES\_METHOD}    & P$\rightarrow$M & 64\% (134/208)& 61\% (51/83) \\
\midrule
\textit{All}             &                 & 23\% (221/978)& 32\% (275/853) \\
\bottomrule
\multicolumn{4}{l}{\scriptsize P\,=\,Paper, M\,=\,Method, T\,=\,Task, D\,=\,Dataset, Me\,=\,Metric}
\end{tabular}
\end{table}

\subsection{Consistency Is Not Correctness}
\label{subsec:consistency}
Consistency comes from a different run than precision (\texttt{temperature=0.7} vs.\ \texttt{0}; Sec.~\ref{subsec:extraction}), so the two are compared as properties of a relation, not of the same outputs. Three \texttt{temperature=0.7} runs of the same abstract overlap by a mean pairwise Jaccard of only .44 (\texttt{gpt-4.1}) and .41 (mini). The two metrics separate cleanly. \texttt{IMPROVES\_OVER} pairs the highest pooled precision (.75) with consistency around the corpus mean (.42 and .54, against means of .44 and .41) --- usually right when produced, but produced unpredictably. Consistency therefore measures reproducibility, not accuracy; a model can be stably wrong. Yao et al.\ \cite{yao2026consistency} report the same, at consistency--accuracy correlations of 0.10--0.30.

\subsection{Automatic Judges Accept More Triples Than the Human Reference}
\label{subsec:judge}
Gemini labels 90\% of the 360 triples as supported and
Claude 86\%, compared with 65\% for the human reference.
Agreement with the human is 71\% and 73\%, respectively,
with Cohen's $\kappa=0.23$ and $0.30$.
Gemini's per-relation agreement ranges from $\kappa=.44$
for \texttt{REPORTS\_METRIC} to .06 for
\texttt{IMPROVES\_OVER} and .03 for \texttt{USES\_METHOD}.

Most disagreements occur when a judge accepts a triple that
the human rejects. The two judges agree with each other on
91\% of triples ($\kappa=.59$), but both accept more triples
than the human. Their agreement does not show that those
triples are correct. The human labels are our reference for
this comparison, although the test--retest check shows that
they are not perfectly consistent. On this sample, neither
judge can replace human verification.

\subsection{What the Profile Buys}
\label{subsec:triage}
Every sampled triple carries a relation type, a human verdict and a blind judge verdict, so a verification policy --- a rule deciding which triples a human reads --- can be replayed over the 360 rows after the fact. Table~\ref{tab:triage} reports, per policy, the \emph{share of triples} sent for human review, the share of the 125 errors \emph{captured}, and the \emph{residual precision} of what survives. Routing by relation type --- reading only the three lowest-precision relations --- captures 62\% of the errors by checking half of the sampled triples and lifts precision from .65 to .83; a random half would capture 50\% in expectation, so the relation signal is worth some twelve points at equal cost. The judge alone is weaker, though not for the obvious reason: when it rejects a triple it is right 28 times out of 36, but it rejects so rarely that it reaches only 22\% of the errors, and 25 of those 36 rejections already fall inside the three routed relations. Two limits bound this. The three relations were chosen on the same verdicts the policies are then scored against, so the measured capture rate may be optimistic for new abstracts; and 50\% of the sampled triples and the .65 baseline both reflect the balanced sample --- reweighted by each relation's true share of extracted triples, the routed relations are just over half of the full worklist and the conclusions stand.

\begin{table}[!b]
\caption{Retrospective review policies on 360 judged triples (125 errors).}
\label{tab:triage}
\centering
\footnotesize
\setlength{\tabcolsep}{3pt}
\begin{tabular}{@{}lccc@{}}
\toprule
Rule & Reviewed & Errors found & Final P \\
\midrule
P0: all triples    & 100\% & 100\% & 1.00 \\
P1: weak types     &  50\% &  62\% &  .83 \\
P2: judge rejects  &  10\% &  22\% &  .71 \\
P3: P1 or P2       &  53\% &  66\% &  .85 \\
\bottomrule
\end{tabular}
\end{table}

% =====================================================================
\section{Discussion}
\label{sec:discussion}
Our results are consistent with a simple account: a relation is reliable to the extent that its truth condition is explicit in the abstract's surface text. \texttt{PROPOSES} and \texttt{IMPROVES\_OVER} have lexical triggers --- ``we propose,'' ``outperforms X'' --- and both land at the top of the pooled table (.72 and .75). \texttt{ADDRESSES\_TASK} has no such trigger: deciding what problem a paper addresses is an interpretation of the whole abstract, and it is the weakest relation in the study (.45). \texttt{USES\_METHOD} (.75) fits the same pattern. The account covers four of the six relations; the two exceptions are named below. This is why our surface-versus-inferential hypothesis failed --- the divide that matters is not how much inference the relation needs, but how explicit its evidence is.

The account's cleanest fit is \texttt{ADDRESSES\_TASK} itself: it is not only the least precise relation but also the source of five of the six hallucinations in the entire study. Two relations fit it less well. \texttt{REPORTS\_METRIC} has the sharpest truth condition in the schema --- a named metric with a concrete number --- yet reaches only .58, and \texttt{EVALUATED\_ON} has an equally overt trigger (``evaluated on X'') at .667. Explicitness is therefore a tendency across our six relations, not a law.
Clarity of the truth condition governs whether a judge can check the relation; it does not govern whether the extractor respects it. \texttt{REPORTS\_METRIC} is also where the automatic judge performs best ($\kappa = .44$): checking for a number is mechanical, while deciding whether a paper ``addresses'' a task is not.

Reliability, however, is not one number per relation: our three measurements do not collapse into a single ordering. \texttt{USES\_METHOD} is the clearest demonstration: usually factually right (.75 pooled), structurally illegal in nearly two thirds of cases (64\% violations), and poorly matched to the tested automatic judge ($\kappa = .03$). Each axis has its own governor: precision follows the explicitness of the truth condition (above); structural validity follows the typing shape --- violations fall as the typing moves away from the paper (Sec.~\ref{subsec:typing}); and automatic verifiability follows whether the condition can be checked by pattern rather than judgment (Sec.~\ref{subsec:judge}). ``Can I trust this relation?'' therefore has three answers, and a practitioner needs the one that matches their failure mode.

For schema authors the account yields a rule that can be applied before any extraction is run: a relation whose truth condition requires judgment may be over-extracted and may need human verification, so either sharpen its definition until it is checkable, or budget human verification for it. When we combine results from both models, precision differs
across relation types. We did not find clear evidence that one model has higher overall precision than the other
($p=0.62$). However, the two models do not rank all six relation types in the same order.
% =====================================================================
\section{Threats to Validity}
Several threats bound the scope of our claims. \textit{Small cells.} With $n=30$ per cell, the intervals are wide; pooling makes the main claim testable, but the ordering \emph{within} the six relations remains indicative --- adjacent relations are not separated, and the defensible statement is only that precision varies and \texttt{ADDRESSES\_TASK} sits at the bottom. \textit{A null tier effect is not equivalence.} At $n=180$ per tier a difference of 0.03 is invisible; the tier is therefore reported as a control the relation effect survives, never as evidence that the tiers are the same.

\textit{The account is an interpretation.} The explanation in Sec.~\ref{sec:discussion} spans six relation types, too few for any correlation to be meaningful; we therefore present it as consistent with three independently measured layers, and we name the relations that fit it least (\texttt{REPORTS\_METRIC}, \texttt{EVALUATED\_ON}) as readily as those that fit it best.

\textit{One annotator.} No inter-annotator agreement is available. We mitigate with a written rubric whose edge cases were frozen before labeling (Sec.~\ref{subsec:verification}), a test--retest kappa of 0.48 reported as measured, two judges from different model families, and the release of every judgment. The annotator was blind to which model produced each triple, reducing the risk of bias based on model identity. Both judges are fast-tier models. They used the same rubric and inputs, but differ in provider and model design. Their results do not isolate the effect of model family or show how frontier judges would behave.

\textit{Precision, not recall.} Verification measures precision by construction; whether every correct triple was found is out of scope, and we claim no completeness. \textit{One domain, one week.} The corpus is 200 CS abstracts from a single submission window, and without entity linking the 978 triples form per-paper stars (1{,}154 nodes, two shared) rather than a graph. \textit{Version drift.} We pin dated model snapshots, fix temperature, and release all prompts; the Gemini judge has no dated snapshot, so we record the served \texttt{modelVersion} at run time; the Claude judge is pinned to \texttt{claude-haiku-4-5-20251001}.

\textit{Clustered observations.} The 360 verdicts come from 155 abstracts, not 360 independent draws. We measure the clustering rather than assume it away (Sec.~\ref{subsec:verification}), widen every interval, and correct the omnibus tests; the heavily singleton cluster-size distribution (61 of the 155 abstracts contribute a single verdict) bounds the damage. The correction costs more than its size suggests --- the relation $p$ rose from 0.003 to 0.012 --- so a weaker effect would not have survived it.

% =====================================================================
\section{Conclusion}
We measured the reliability of LLM-based knowledge graph extraction per individual relation type: from 200 arXiv CS abstracts, 360 sampled triples were each judged against the source abstract. Pooled precision varies by relation type (.45 to .75); we did not detect an overall difference between the two
model tiers. The dominant failure is over-reading rather than fabrication, and LLM judges accept nearly every triple they are shown, so the check cannot be delegated: human verification effort is the scarce resource. The relation type is known at extraction time, before any triple is read, so it is a free triage signal for spending that effort: in our sample, verifying only the three weakest relations catches 62\% of the errors by checking half of the sampled triples.

% =====================================================================
\newpage
\section*{Acknowledgment}
Claude (Anthropic) assisted with language editing and
feedback on manuscript structure. OpenAI Codex suggested
wording in the Abstract and selected passages of the
Introduction, Study Design, Results, Discussion, and
Conclusion. The authors reviewed the suggestions and
are responsible for the manuscript. GPT-4.1, Gemini,
and Claude were also used as study models, as described
in Sec.~\ref{sec:design}.

\bibliographystyle{IEEEtran}
\bibliography{refs}

@article{carta2023iterative,
title={Iterative Zero-Shot {LLM} Prompting for Knowledge Graph Construction}, 
      author={Salvatore Carta and Alessandro Giuliani and Leonardo Piano and Alessandro Sebastian Podda and Livio Pompianu and Sandro Gabriele Tiddia},
      year={2023},
      eprint={2307.01128},
      archivePrefix={arXiv},
      primaryClass={cs.CL},
      journal = {arXiv preprint arXiv:2307.01128}
}

@article{chen2025effective,
      title={Are Large Language Models Effective Knowledge Graph Constructors?}, 
      author={Ruirui Chen and Weifeng Jiang and Chengwei Qin and Bo Xiong and Fiona Liausvia and Dongkyu Choi and Boon Kiat Quek},
      year={2025},
      eprint={2510.11297},
      archivePrefix={arXiv},
      primaryClass={cs.CL},
      journal = {arXiv preprint arXiv:2510.11297}
}

@inproceedings{mihindukulasooriya2023text2kgbench,
  author       = {Nandana Mihindukulasooriya and
                  Sanju Tiwari and
                  Carlos F. Enguix and
                  Kusum Lata},
  title        = {Text2{KGB}ench: {A} Benchmark for Ontology-Driven Knowledge Graph Generation
                  from Text},
  booktitle    = {The Semantic Web - {ISWC} 2023 - 22nd International Semantic Web Conference,
                  Athens, Greece, November 6-10, 2023, Proceedings, Part {II}},
  series       = {Lecture Notes in Computer Science},
  volume       = {14266},
  pages        = {247--265},
  publisher    = {Springer},
  year         = {2023},
}

@inproceedings{luan-etal-2018-multi,
    title = "Multi-Task Identification of Entities, Relations, and Coreference for Scientific Knowledge Graph Construction",
    author = "Luan, Yi  and
      He, Luheng  and
      Ostendorf, Mari  and
      Hajishirzi, Hannaneh",
    booktitle = "Proceedings of the 2018 Conference on Empirical Methods in Natural Language Processing",
    year = "2018",
    pages = "3219--3232",
}

@inproceedings{zhang-etal-2024-scier,
    title = "{S}ci{ER}: An Entity and Relation Extraction Dataset for Datasets, Methods, and Tasks in Scientific Documents",
    author = "Zhang, Qi  and
      Chen, Zhijia  and
      Pan, Huitong  and
      Caragea, Cornelia  and
      Latecki, Longin Jan  and
      Dragut, Eduard",
    booktitle = "Proceedings of the 2024 Conference on Empirical Methods in Natural Language Processing",
    year = "2024",
    pages = "13083--13100",
}

@inproceedings{angeli-etal-2015-leveraging,
    title = "Leveraging Linguistic Structure For Open Domain Information Extraction",
    author = "Angeli, Gabor  and
      Johnson Premkumar, Melvin Jose  and
      Manning, Christopher D.",
    booktitle = "Proceedings of the 53rd Annual Meeting of the Association for Computational Linguistics and the 7th International Joint Conference on Natural Language Processing (Volume 1: Long Papers)",
    year = "2015",
    pages = "344--354"
}

@inproceedings{ghanem2024finetuning,
  title     = {Fine-Tuning vs.\ Prompting: Evaluating the Knowledge Graph
               Construction with {LLMs}},
  author    = {Ghanem, Hussam and Cruz, Christophe},
  booktitle = {Proceedings of the 3rd International Workshop on Knowledge
               Graph Generation from Text (Text2{KG})},
  series    = {CEUR Workshop Proceedings},
  volume    = {3747},
  year      = {2024},
}

@inproceedings{ghanem2025enhancing,
  author    = {Hussam Ghanem and Christophe Cruz},
  title     = {Enhancing Knowledge Graph Construction: Evaluating with
               Emphasis on Hallucination, Omission, and Graph Similarity Metrics},
  booktitle = {Knowledge Graphs and Semantic Web},
  series    = {Lecture Notes in Computer Science},
  volume    = {15459},
  pages     = {32--46},
  publisher = {Springer},
  year      = {2025},
  doi       = {10.1007/978-3-031-81221-7_3}
}

@inproceedings{huang2024graphjudger,
  title     = {Can {LLMs} be Good Graph Judge for Knowledge Graph Construction?},
  author    = {Huang, Haoyu and Chen, Chong and Sheng, Zeang and Li, Yang and Zhang, Wentao},
  booktitle = {Proceedings of the 2025 Conference on Empirical Methods in
               Natural Language Processing},
  pages     = {10929--10948},
  year      = {2025},
}

@article{yao2026consistency,
  title   = {Consistency--accuracy correlation in hard-prompted {LLMs} for entity
             and relation extraction: empirical findings from plant-health data},
  author  = {Yao, Xinzhi and N{\'e}dellec, Claire and Xia, Jingbo and Bossy, Robert},
  journal = {Genomics \& Informatics},
  volume  = {24},
  pages   = {3},
  year    = {2026},
}

@inproceedings{tan-etal-2022-revisiting,
    title = "Revisiting {D}oc{RED} - Addressing the False Negative Problem in Relation Extraction",
    author = "Tan, Qingyu and Xu, Lu and Bing, Lidong and Ng, Hwee Tou and Aljunied, Sharifah Mahani",
    booktitle = "Proceedings of the 2022 Conference on Empirical Methods in Natural Language Processing",
    month = dec,
    year = "2022",
    address = "Abu Dhabi, United Arab Emirates",
    publisher = "Association for Computational Linguistics",
    pages = "8472--8487",
    doi = "10.18653/v1/2022.emnlp-main.580"
}

@inproceedings{wan-etal-2023-gpt,
    title = "{GPT}-{RE}: In-context Learning for Relation Extraction using Large Language Models",
    author = "Wan, Zhen and Cheng, Fei and Mao, Zhuoyuan and Liu, Qianying and Song, Haiyue and Li, Jiwei and Kurohashi, Sadao",
    booktitle = "Proceedings of the 2023 Conference on Empirical Methods in Natural Language Processing",
    month = dec,
    year = "2023",
    address = "Singapore",
    publisher = "Association for Computational Linguistics",
    pages = "3534--3547",
    doi = "10.18653/v1/2023.emnlp-main.214"
}
\end{document}